\documentclass[a4paper]{esannV2}  
\usepackage{graphicx}
\usepackage[utf8]{inputenc}
\usepackage{amssymb,amsmath,array,booktabs}
\usepackage{xcolor}
\usepackage[hyperfootnotes=false]{hyperref}

\newcommand{\na}{\textcolor{gray}{--}}        

\DeclareRobustCommand{\gcode}[1]{{\scriptsize\mbox{#1}}}
\DeclareRobustCommand{\aei}{\gcode{MICIU/AEI/}\allowbreak\gcode{10.13039/501100011033}}  

\let\oldthebibliography\thebibliography
\renewcommand{\thebibliography}[1]{\oldthebibliography{#1}\setlength{\itemsep}{0pt}\setlength{\parskip}{0pt}}
\begin{document}

\title{Remove, Compensate, Fold or Factorize? Benchmarking FFN Neuron Pruning in LLMs}

\author{
J.~I. Mestre\textsuperscript{1},
A. Fern\'andez-Hern\'andez\textsuperscript{1}, 
C. P\'erez-Corral\textsuperscript{1}, 
\\
V. Navarro Arroyo\textsuperscript{1},
M.~F. Dolz\textsuperscript{2}, 
E.~S. Quintana-Ort\'i\textsuperscript{1}
\thanks{This research was funded by projects \gcode{PID2023-146569NB-C21/C22} (\aei{} and ERDF/UE). C.~Pérez-Corral was supported by grant \gcode{CIACIF/2024/412} (\emph{Generalitat Valenciana} and ESF+), A.~Fernández-Hernández by predoctoral grant \gcode{PREP2023-001826} (\aei{} and ESF+), and M.~F.~Dolz by project \gcode{CNS2025-165098} (\aei{}) and Plan Gen--T project \gcode{CIESGT/2026/011} (\emph{Generalitat Valenciana}).}
%
%
\vspace{.3cm}\\
%
\textsuperscript{1}Universitat Politècnica de València, València, Spain
%
\vspace{.1cm}\\
\textsuperscript{2}Universitat Jaume I, Castelló, Spain \\
}

\maketitle

\begin{abstract}
Pruning feed-forward neurons yields smaller dense LLMs, but published results confound methods with models, budgets, calibration and recovery. We classify methods by neuron operation and benchmark 28 with public code, plus four controls, on six models, with authors' recipes and shared defaults. At equal feed-forward width, a least-squares refit of most selectors' kept neurons halves their mean zero-shot spread (15.1 to 7.8) and raises magnitude selection from below random to above refitted random, which still trails the best by 2.7--8.3 points on 7--8B models. For the best methods, MMLU degrades faster than zero-shot accuracy. Width pruning reduces batch-1 decode latency only with CUDA graphs.
\end{abstract}

\section{Introduction}\label{sec:intro}

The feed-forward network (FFN) contains 64\,\% of Llama-2-7B's parameters~\cite{touvron2023llama2}. Unlike unstructured masks, removing FFN neurons yields a smaller dense model. Yet published evaluations differ in models, budgets and recovery.

Surveys classify what is pruned and when~\cite{zhu2024survey,cheng2024survey}; benchmarks target knowledge~\cite{jaiswal2024kick} or speedup~\cite{beyondflops2026}. Here, all methods run from public code in one protocol. We ask which methods lead in quality, memory and latency, under each recipe and a common allocation, and what selection and compensation contribute.

We contribute (i) an organization of methods by neuron operation; (ii) a benchmark of quality, memory, latency and compression cost for 28 published methods and baselines and four controls on six models from five families; (iii) a shared least-squares refit, used as a control, that separates selection from compensation; and (iv) documented integrations of every method, released at \url{https://github.com/jmiravet/FFN-Structural-Pruning-Benchmark}.

\section{A taxonomy of structured FFN compression}\label{sec:taxonomy}

Gated (GLU) FFNs (Llama, Qwen, Mistral, Gemma) compute $\mathrm{FFN}(x)=W_d(\sigma(W_gx)\odot W_ux)=\sum_i d_i\,\sigma(g_i^\top x)(u_i^\top x)$, so \emph{neuron}~$i$ is $(g_i,u_i,d_i)$.

\textbf{Removal (R).} The lowest-scoring neurons are deleted and no weights are updated. Selection is magnitude-based (DepGraph~\cite{fang2023depgraph}, Mag-sp~\cite{an2024flap}, MAW~\cite{martra2025ppm}), activation-guided (Wanda-sp~\cite{an2024flap,sun2024wanda}, AMP~\cite{mugnaini2025amp}, CFSP~\cite{wang2025cfsp}), gradient-based (LLM-Pruner~\cite{ma2023llmpruner}, NIRVANA~\cite{ai2026nirvana}), learned or searched (PruneNet~\cite{sengupta2025prunenet}, Bonsai~\cite{dery2024bonsai}) or ICA-based (Functional Networks~\cite{liu2025functional}).

\textbf{Removal with compensation (C).} Kept parameters are updated on calibration data to offset the removal: FLAP~\cite{an2024flap} adds removed neurons' mean output to the bias, GRASPrune~\cite{wang2026grasprune} learns global gates and rescales kept neurons, and OSSCAR~\cite{meng2024osscar} and Putri~\cite{putri2026} refit $W_d$ by least squares, within a combinatorial search and layer by layer, respectively. The ridge least-squares (LS) refit of $W_d$, as in ZipLM~\cite{kurtic2023ziplm}, is
\begin{equation}\label{eq:ls}
W_d'=\operatorname*{arg\,min}_{W}\|W_dH-WH_S\|_F^2+\lambda\|W\|_F^2=W_dHH_S^\top(H_SH_S^\top+\lambda I)^{-1},
\end{equation}
with $H$ ($H_S$) all (kept) neurons' activations on calibration inputs from the already pruned, refit model. LLM Surgeon~\cite{vanderouderaa2024surgeon} updates weights with Kronecker-factored curvature; its code applies the update as masks (C$^m$).

\textbf{Merging or folding (M).} Similar neurons are merged; Model Folding~\cite{wang2025folding} finds them by data-free k-means. MKA~\cite{liu2024mka} merges layers, reducing depth.

\textbf{Projection and low rank (P).} Neurons are kept: SliceGPT~\cite{ashkboos2024slicegpt} deletes hidden dimensions after a PCA rotation, and SVD-LLM~\cite{wang2025svdllm}, ASVD~\cite{yuan2023asvd}, Basis Sharing~\cite{wang2025basis} and Dobi-SVD~\cite{wang2025dobi} factorize at low rank.

\textbf{Other families.} Depth pruning (D: SLEB, Shortened LLaMA, BlockPruner~\cite{song2024sleb,kim2024shortened,zhong2025blockpruner}) drops blocks. Unstructured masks (U: Wanda~\cite{sun2024wanda}, SparseGPT~\cite{frantar2023sparsegpt}) and C$^m$ save neither memory nor latency on dense kernels.

\section{Benchmark protocol}\label{sec:protocol}

\textbf{Fidelity rule.} We integrate 28 published methods and baselines whose official or library-integrated code prunes decoder LLMs, each with its authors' recipe (calibration size, allocation, compensation, recovery). Patches only remove architecture hard-coding or fix bugs; deviations are given in footnotes. Where a recipe is unspecified, a shared default applies. We do not port methods beyond their code.\footnote{FLAP, Wanda-sp, Mag-sp, OSSCAR and AMP share one QKV head mask, undefined under grouped-query attention, so they run natively only on Llama-2-7B and Pythia-410M.} Implementation details and hyperparameters are in the repository.

\textbf{Models and settings.} We evaluate six BF16 models: Llama-2-7B~\cite{touvron2023llama2}, Qwen2.5-7B~\cite{qwen2025qwen25}, Qwen3-8B~\cite{yang2025qwen3} (post-trained), Mistral-7B-v0.1~\cite{jiang2023mistral}, Gemma-2-2B~\cite{gemma2024gemma2} and Pythia-410M~\cite{biderman2023pythia} (GELU FFN with biases). The \emph{native setting} follows each paper's recipe, removing 20, 30, 40 or 50\,\% of the total parameters (counting embeddings) from the components each method prunes. The \emph{FFN-only setting} fixes the allocation and removes that ratio of neurons per layer (widths multiple of 128) for 14 published methods and controls Random and Magnitude (smallest weight norm), so only selection and treatment differ. At 30 and 50\,\%, the \emph{+LS variant} refits $W_d$ of the kept neurons with Eq.~(\ref{eq:ls}), replacing each method's own compensation to isolate selection; on Random and Magnitude it gives the Random\,+\,LS and Magnitude\,+\,LS controls. FLAP, CFSP and NIRVANA also use their own per-layer allocation at equal total width. The five recovery-prescribing methods share LLM-Pruner's LoRA~\cite{hu2022lora}, merged before evaluation. We call each (model, ratio) combination a pair: 24 per setting (six models, four ratios) and 12 for the +LS variant (30 and 50\,\%).

\textbf{Data and metrics.} All calibration data come from C4-train~\cite{corpora}, 128 sequences of 2048 tokens unless a recipe sets others; 128 disjoint ones serve for validation. The refit uses the default set, also for calibration-free selectors, with $\lambda$ chosen per layer on validation. We report WikiText-2 and PTB perplexity (PPL)~\cite{corpora}, seven-task zero-shot accuracy (ZS)~\cite{zstasks} and 5-shot MMLU~\cite{hendrycks2021mmlu} (lm-evaluation-harness~\cite{gao2024lmeval}), plus compression time, peak memory and prefill/decode latency, eager and with CUDA graphs. A paired bootstrap over questions of the seven-task mean, Holm-corrected per model, compares OSSCAR, FLAP, CFSP, Wanda-sp, Putri and Magnitude\,+\,LS at 30\,\%. Each method uses one seed (total 1733 GPU-h).\footnote{Runs use H100 or H200 GPUs; memory and latency are measured on one H200 NVL.}

\section{Results}\label{sec:results}

\begin{table}[t]
\centering\scriptsize
\setlength{\tabcolsep}{1.5pt}\renewcommand{\arraystretch}{0.9}
\begin{tabular}{@{}l@{\hspace{4pt}}c@{\hspace{9pt}}*{5}{r@{\hspace{2pt}}r@{\hspace{9pt}}}r@{\hspace{2pt}}r@{}}  
\toprule
 & & \multicolumn{2}{c}{Llama-2} & \multicolumn{2}{c}{Qwen2.5} & \multicolumn{2}{c}{Qwen3} & \multicolumn{2}{c}{Mistral} & \multicolumn{2}{c}{\makebox[0pt]{Gemma-2}} & \multicolumn{2}{c}{Pythia}\\[-1pt]
 & & \multicolumn{2}{c}{7B} & \multicolumn{2}{c}{7B} & \multicolumn{2}{c}{8B} & \multicolumn{2}{c}{7B} & \multicolumn{2}{c}{2B} & \multicolumn{2}{c}{410M}\\
\cmidrule(lr){3-4}\cmidrule(lr){5-6}\cmidrule(lr){7-8}\cmidrule(lr){9-10}\cmidrule(lr){11-12}\cmidrule(lr){13-14}
Method & Op & ZS & +LS & ZS & +LS & ZS & +LS & ZS & +LS & ZS & +LS & ZS & +LS\\
\midrule
Dense &  & 66.9 &  & 70.7 &  & 69.9 &  & 71.3 &  & 66.5 &  & 46.4 & \\
\midrule
Random$^\circ$ & R & 54.4 & 55.4 & 56.3 & 56.8 & 51.4 & 55.9 & 56.5 & 58.6 & 51.5 & 54.8 & 39.3 & 43.8\\
Magnitude$^\circ$ & R & 44.7 & 59.4 & 48.4 & 59.9 & 41.4 & 58.6 & 47.0 & 60.0 & 34.9 & 55.1 & 35.3 & {\fontseries{b}\selectfont 44.2}\\
\midrule
DepGraph$^\circ$ & R & 44.9 &  & 48.5 &  & 41.6 &  & 47.6 &  & 35.5 &  & 35.2 & \\
Mag-sp$^\circ$ & R & 38.3 &  & 45.0 &  & 36.2 &  & 35.3 &  & 34.8 &  & 37.2 & \\
MAW$^\circ$ & R & 55.7 & 59.8 & 57.7 & 59.6 & 54.4 & 57.8 & 60.7 & {\fontseries{b}\selectfont 61.3} & 54.1 & {\fontseries{b}\selectfont 56.8} & 37.3 & 43.0\\
Wanda-sp & R & 61.2 & 61.0 & 62.2 & 61.5 & 60.9 & 62.1 & {\fontseries{b}\selectfont 61.1} & 61.1 & 55.8 & 56.0 & 36.1 & 43.2\\
AMP & R & 59.0 & 58.8 & 57.6 & 57.9 & 56.3 & 56.1 & 55.9 & 56.8 & 55.9 & 55.1 & 39.2 & 36.8\\
CFSP & R & 61.3 & 61.1 & 61.6 & 60.4 & 60.9 & 61.3 & {\fontseries{b}\selectfont 61.1} & 60.3 & {\fontseries{b}\selectfont 56.8} & 56.1 & 37.3 & 43.2\\
LLM-Pruner & R & 57.9 & 58.7 & 58.4 & 57.6 & 55.4 & 56.1 & 55.4 & 55.9 & 54.2 & 54.5 & 37.7 & 43.4\\
NIRVANA & R & 58.4 & 58.9 & 57.3 & 57.7 & 55.5 & 55.5 & 55.3 & 55.3 & 54.6 & 54.3 & 40.2 & 43.5\\
PruneNet$^\circ$ & R & 48.7 & 55.6 & 56.6 & 57.4 & 47.8 & 57.2 & 55.8 & 59.1 & 50.5 & 54.2 & 39.6 & 43.5\\
Funct.\ Networks & R & 56.8 & 57.8 & 55.5 & 56.1 & 53.4 & 55.5 & 55.3 & 45.5 & 52.8 & 55.2 & 40.6 & 43.5\\
FLAP & C & 61.2 & 61.0 & 61.6 & 60.7 & 61.2 & 62.0 & 60.8 & 60.2 & 56.5 & 55.9 & 41.5 & 43.5\\
OSSCAR & C & {\fontseries{b}\selectfont 61.7} & {\fontseries{b}\selectfont 61.7} & {\fontseries{b}\selectfont 63.0} & {\fontseries{b}\selectfont 62.8} & {\fontseries{b}\selectfont 62.8} & {\fontseries{b}\selectfont 62.9} & 61.0 & 60.9 & 56.6 & 56.3 & {\fontseries{b}\selectfont 43.7} & 43.9\\
Putri & C & 61.5 & 61.0 & \na & \na & 61.5 & 61.4 & \na & \na & \na & \na & \na & \na\\
Model Folding$^\circ$ & M & 44.3 & 57.1 & 50.5 & 58.2 & 47.6 & 58.8 & 46.1 & 60.0 & 36.9 & 55.2 & 35.9 & 43.2\\
\bottomrule
\end{tabular}
\caption{FFN-only setting, 30\,\% of neurons per layer: ZS (\%) without and with the LS refit of Eq.~(\ref{eq:ls}) (+LS). Op: operation (R: removal; C: removal with compensation; M: merging); $^\circ$: selection without calibration; blank: not refit; \na: unsupported; bold: best per column.}
\label{tab:ffn}
\end{table}

\begin{table}[t]
\centering\scriptsize
\setlength{\tabcolsep}{3.2pt}\renewcommand{\arraystretch}{0.9}
\begin{tabular}{@{}lc r r r r r r r r@{}}
\toprule
Method & Op & \%F & PPL & ZS & MMLU & Mem & Pre & Dec & Comp.\,h\\
\midrule
Dense &  & 0.0 & 5.47 & 66.9 & 45.7 & 13.7 & 19.8 & 10.37 & --\\
\midrule
DepGraph$^\circ$~\cite{fang2023depgraph} & R & 30.8 & 11.6k & 35.3 & 23.9 & {\fontseries{b}\selectfont 9.5} & 32.1 & 10.08 & $<$.01\\
Mag-sp$^\circ$~\cite{an2024flap} & R & 26.5 & 55k & 36.2 & 25.0 & 10.4 & 35.8 & 10.37 & $<$.01\\
MAW$^\circ$~\cite{martra2025ppm} & R & 47.7 & 30.98 & 44.6 & 26.9 & 9.6 & 16.9 & 10.50 & $<$.01\\
Wanda-sp~\cite{an2024flap} & R & 31.2 & 13.90 & 56.2 & 27.3 & 10.0 & 26.6 & 10.84 & 0.01\\
AMP~\cite{mugnaini2025amp} & R+L & 31.2 & 10.66 & {\fontseries{b}\selectfont 60.2} & 28.5 & 9.6 & 26.6 & 11.92 & 1.16\\
CFSP~\cite{wang2025cfsp} & R+L & 46.6 & {\fontseries{b}\selectfont 9.25} & 59.3 & {\fontseries{b}\selectfont 39.1} & 9.7 & 16.7 & 10.65 & 0.87\\
LLM-Pruner~\cite{ma2023llmpruner} & R+L & 31.2 & 14.99 & 58.8 & 25.7 & 9.7 & 24.0 & 10.25 & 1.07\\
NIRVANA\footnotemark\xdef\fnNIRVANA{\arabic{footnote}}~\cite{ai2026nirvana} & R+L & 31.8 & 302 & 37.0 & 23.0 & 9.7 & 16.8 & 10.40 & 0.85\\
PruneNet$^\circ$~\cite{sengupta2025prunenet} & R & 46.7 & 545 & 39.4 & 25.6 & 9.7 & 25.8 & 10.78 & 1.81\\
Bonsai~\cite{dery2024bonsai} & R & 35.2 & 13.65 & 58.5 & 28.4 & -- & -- & -- & 2.38\\
Funct.\ Networks~\cite{liu2025functional} & R & 46.7 & 16.20 & 49.4 & 28.4 & 9.7 & 30.6 & 10.78 & 1.21\\
FLAP~\cite{an2024flap} & C & 44.4 & 10.81 & 56.1 & 31.8 & 9.7 & 27.8 & 10.67 & $<$.01\\
GRASPrune~\cite{wang2026grasprune} & C & 32.9 & 10.56 & 54.8 & 25.4 & 9.7 & 34.6 & 11.03 & 0.06\\
OSSCAR~\cite{meng2024osscar} & C & 31.2 & 13.58 & 59.2 & 31.6 & 9.7 & 45.6 & 10.43 & 0.05\\
Putri~\cite{putri2026} & C & 35.8 & 66.31 & 43.8 & 25.5 & 9.7 & 25.8 & 10.21 & 0.25\\
LLM Surgeon~\cite{vanderouderaa2024surgeon} & C$^m$ & 0.0 & 20.54 & 56.2 & 26.0 & 13.7 & 19.7 & 11.35 & 9.37\\
MKA\footnotemark\xdef\fnMKA{\arabic{footnote}}~\cite{liu2024mka} & M & 31.2 & 544 & 50.0 & 41.3 & 9.7 & 13.9 & 7.41 & 0.01\\
SliceGPT~\cite{ashkboos2024slicegpt} & P & 36.7 & 39.61 & 50.7 & 27.6 & 9.7 & 16.3 & 10.45 & 0.12\\
SVD-LLM~\cite{wang2025svdllm} & P & 31.2 & 28.91 & 50.3 & 27.5 & 9.7 & 51.0 & 12.87 & 0.10\\
ASVD~\cite{yuan2023asvd} & P & 19.5 & 705 & 35.5 & 24.1 & 9.7 & 43.2 & 12.59 & 1.02\\
Basis Sharing~\cite{wang2025basis} & P & 22.7 & 24.35 & 52.4 & 27.2 & 10.0 & 74.4 & 12.98 & 0.32\\
Dobi-SVD~\cite{wang2025dobi} & P & 30.3 & 33.85 & 46.2 & 25.2 & 10.1 & 33.4 & 14.18 & 56.9\\
SLEB~\cite{song2024sleb} & D & 31.2 & 13.07 & 50.4 & 25.0 & 9.7 & 13.9 & 7.41 & 0.73\\
Shortened LLaMA~\cite{kim2024shortened} & D+L & 31.2 & 10.05 & 54.0 & 26.7 & 9.7 & 13.9 & 7.41 & 0.70\\
BlockPruner~\cite{zhong2025blockpruner} & D & 25.0 & 17.70 & 50.2 & 24.9 & 9.7 & {\fontseries{b}\selectfont 13.2} & {\fontseries{b}\selectfont 6.61} & 3.26\\
\bottomrule
\end{tabular}
\caption{Native setting, Llama-2-7B, 30\,\% of total parameters (25--31\,\% achieved). Op: as in Table~\ref{tab:ffn}, plus C$^m$: masked compensation; P: projection/low rank; D: depth. \%F: \% of FFN removed. PPL: WikiText-2. MMLU: 5-shot (chance 25). Mem: peak GB. Pre/Dec: prefill of 512 tokens (ms) / decode (ms/token), batch 1, eager. Comp.\,h: GPU hours (incl.\ searches, LoRA). +L: with LoRA recovery; $^\circ$: no calibration; --: not measured; bold: best structured.}
\label{tab:native}
\end{table}

\textbf{Selection versus compensation.}
Without refit, Mag-sp, DepGraph, Model Folding and Magnitude fall below Random in ZS in 21--24 of 24 pairs (Table~\ref{tab:ffn}). With the refit, Magnitude gains 6.5--24.6 points and beats Random in all pairs. It also beats Random\,+\,LS in ZS in 11 of 12 pairs, but not in MMLU.
The refit helps the selectors below Random most (over 10 points on average for Magnitude and Model Folding) and changes FLAP, OSSCAR and Putri by at most 0.9 points on GLU models at 30\,\%, like their own compensation. The best-to-worst selector gap, averaged over pairs, falls from 15.1 to 7.8 points.
Selection remains relevant: on 7--8B models, Random\,+\,LS trails the best refitted selector by 2.7--8.3 points. On Pythia-410M, Magnitude\,+\,LS is the best refitted selector.
PTB PPL is not restored: Magnitude\,+\,LS is at 17.9$\times$ dense (Llama-2-7B, 30\,\%).

\footnotetext[\fnNIRVANA]{Run with the default allocation of the released code.}%
\footnotetext[\fnMKA]{We apply the merge omitted in the code and calibrate on C4, not on MMLU test data.}%
\textbf{Ranking and knowledge at equal FFN width.}
OSSCAR is within 1.2 ZS points of the leader in all 24 pairs but leads by more than 1 point in only 3.
In paired tests (FFN-only, 30\,\%; Llama-2-7B, Qwen2.5-7B, Qwen3-8B), no difference below one point is significant after Holm correction. OSSCAR significantly beats the rest only on Qwen3-8B ($+1.15$ to $+1.96$), and every tested method beats Magnitude\,+\,LS on all three.
This ranking holds across the GLU models but not on Pythia-410M, where AMP, Wanda-sp, CFSP, LLM-Pruner and MAW fall below Random at 20--30\,\%.
Against uniform widths of equal total, FLAP's and NIRVANA's own allocations lower ZS in 22 of 24 pairs; CFSP's has no consistent effect.
MMLU degrades faster~\cite{jaiswal2024kick}: in all GLU pairs the best method keeps less above-chance accuracy in MMLU than ZS (51.1--69.9 vs.\ 68.5--83.3\,\% of dense at 30\,\%); 22 of 82 MMLU results are below 30\,\%.

\textbf{Native setting and recovery.}
The best R or C method beats every M, P and D one in 20 of 24 pairs, including all on 7--8B models (by 0.7--6.8 points), but not Shortened LLaMA on Gemma-2-2B at 30--40\,\%.
LoRA adds 0.2--16.7 ZS points. On Llama-2-7B at 30\,\% (Table~\ref{tab:native}), AMP leads in ZS, ahead of CFSP and OSSCAR (best without recovery); CFSP leads in 14 of 24 pairs. Wanda and SparseGPT (U) retain dense ZS without reducing memory.

\textbf{Memory, latency and cost.}
At equal FFN width, memory and latency are measured once per shape: on the 7--8B models batch-1 eager prefill falls by 5.1--23.9\,\% but decode does not; with CUDA graphs, 50\,\% width pruning reduces decode latency by 13.0--19.5\,\% on GLU models and depth pruning (SLEB, 30\,\%) by 30.5--40.8\,\%.
Native FLAP and OSSCAR prefill at 1.4$\times$ and 2.3$\times$ dense, as their widths are not multiples of 128; aligned, at 0.86$\times$ and 0.84$\times$. Batch 8 and 2048-token inputs preserve the latency ordering.
On Llama-2-7B, 12 of 25 methods compress in under 20~min; LoRA adds 0.7--1.2~h.

\section{Conclusions}\label{sec:conclusions}

Under authors' recipes, methods that prescribe LoRA lead in ZS on 7--8B models and depth pruning decodes fastest. Without recovery, a shared LS refit, the basic reconstruction where none is specified, halves the gap between criteria at equal width. We recommend comparing criteria after a common refit and before recovery, aligning widths to 128, timing decode with CUDA graphs, and reporting MMLU and PTB.

\begin{footnotesize}
\bibliographystyle{ieeetr}  
\bibliography{refs}
\end{footnotesize}

\end{document}